\documentclass[11pt]{article}
\usepackage[letterpaper,left=1.03in,right=1.03in,top=.95in,bottom=1in,headheight=14pt]{geometry}
\usepackage{amsmath,amssymb,booktabs,xcolor}
\definecolor{ink}{RGB}{19,65,85}
\newcommand{\E}{\mathbb E}
\newcommand{\ind}{\mathbf 1}
\newcommand{\head}[1]{\par\bigskip\noindent{\large\bfseries\color{ink}#1}\par\smallskip}
\newcommand{\sub}[1]{\par\medskip\noindent\textbf{#1}\enspace}
\newcommand{\capline}[1]{\par\smallskip{\small\noindent #1\par}}
\begin{document}
\thispagestyle{plain}
\noindent{\color{ink}\sffamily\bfseries\LARGE When to Check in Batched pass@k}\par
\smallskip\noindent{\large Learning the next split from paid answers}\par
\medskip\noindent{\large Ruize Sun}\par

\medskip\noindent\textbf{Abridged methods edition.}
Empirical results and benchmark data are omitted. All examples below
are constructed; the comparisons are not measurements of a deployed system.
\par\medskip
\noindent\textbf{Abstract.}
Stopping hides what other batch schedules would cost. For exchangeable
grade--cost pairs, we estimate a fixed schedule's expected bill with minimum
variance among estimators unbiased for every such law under the given logging
design. On iid problems with costs bounded above and away from zero, learning
from paid batches matches the leading hard-budget mean squared error of the
cheapest fixed schedule using the same pass estimator. At unit cost, both
the learner and balanced schedules attain the minimax limit against interleaved
sampling.
A synthetic example shows why a smaller variance need not improve the
choice of a schedule.

\head{1\quad Six missing answers}
\noindent
After one failure and one success, a $2+6$ run stops. What would a
$1+7$ run have cost? Six answers are missing. Both splits pass, and the
extra charge is nonnegative but unknown. A first-position hit makes checking at one weakly cheaper.

Fix eight potential answers with binary grades and nonnegative charges $L_i$.
Let $H$ be the first correct position, or $\infty$ if none is correct.
Order $j$ answers together; if they all fail, order the remaining $8-j$ together.
Pay for each entire batch. With a fixed stream and verifier, the score is $\ind\{H\le 8\}$.
Indeed $H$ gives every prefix score, as in Sarkar and Baichoo~\cite[§7, p.~10]{sarkar}.
The total charge is
\[
 C_j=\sum_{i=1}^j L_i+\ind\{H>j\}\sum_{i=j+1}^8 L_i .
\]
The first suffix term matches $r=j+1$ in Huang's ordered bill~\cite[App.~B.1,
p.~7, (17)]{huang}. Here every suffix term shares one gate. Huang's
(18) and (21) average over permutations. Subtraction gives, for $1\le j\le 6$,
\begin{equation}
 C_{j+1}-C_j=\ind\{H\le j\}L_{j+1}
 -\ind\{H=j+1\}\sum_{i=j+2}^8 L_i . \label{eq:move}\end{equation}
\noindent
The two terms reflect different events. On an early hit, checking later
buys one extra answer. If the hit comes exactly at the new checkpoint,
checking later avoids an entire suffix. Neither event changes the score.

\sub{A missing suffix can reverse the sign.}
Shuffle one success of length 1 and seven failures of length 10.
Log $2+6$ and ask for $\Delta=\E[C_1-C_2]$.
Checking at one costs 10 less for $H=1$ and 60 more for $H=2$, so
$\Delta=(60-10)/8=6.25$. Pricing the six unseen answers at the second
answer's length on $H=2$ gives $(6-10)/8=-0.5$: the wrong sign.

\sub{Two objectives.}
Choosing a split for a fixed law is different from protecting against the
worst law. At unit cost with one uniform hit, a $4+4$ split costs six calls
on average, versus seven and one eighth for $1+7$. If all eight positions
are hits, the same splits cost four calls and one, respectively.

\newpage
\head{2\quad What can a paid prefix tell us?}
\sub{Whole-batch theorem.}
Let the $K$ pairs of binary grades and square-integrable costs be jointly
exchangeable. One can shuffle prespecified seeds before generation without
buying all answers, provided batching leaves potential outcomes unchanged.
Fix logging checkpoints before this problem: independent past data may inform
them, but this problem's failure lengths cannot. Pay for and observe every
pair through the first hitting batch, or all $K$ if none. For $n$ observed attempts, final batch size $b$ and $r$
successes, let $A,R$ be the observed mean failure and success costs
respectively (zero for an empty class). If $r=0$, set $p_t=1$; otherwise set
\[
 p_t=\begin{cases}
 1 & 0\le t\le n-b,\\
 \binom{n-t}{r}/\binom br & n-b<t\le n,\\
 0 & n<t\le K .
 \end{cases}
 \qquad U_t=A p_{t+1}+R(p_t-p_{t+1})\quad(t<K).
\]
For a fixed target partition with the same stopping rule, sum $(e-t)U_t$
over its batches $(t,e]$. For each fixed logging design this uniquely
minimizes variance among estimators from this log unbiased under every
exchangeable law for that design, not just on average across designs.
This holds for fixed contrasts too. The logging partition recovers
its own bill exactly. The variable $V_t=L_{t+1}\ind\{H>t\}$ is observable: an unbought
position implies an earlier hit. Given the logging partition and both
observed cost multisets by grade, $U_t$ is its conditional mean (Appendix~C).
Unbiasedness does not extend to a choice optimized on that same log.

\sub{Same log, different estimates.}
Compare the fill-in $D_0$ and an unbiased estimate $D$ from the same $2+6$ log:
\[
 D_0=-L_2\ind\{H=1\}+6L_2\ind\{H=2\},\qquad
 D=L_1+7L_2\ind\{H>1\}-C_2 .
\]
Conditioning $D$ gives $U=-R$ for two early successes, $3R-A/2$
for one, and $r(A-R)$ for none. With two early failures the realized
$C_1-C_2$ is zero, yet $U$ need not vanish: it targets a permutation mean.

\medskip\noindent
In the example in §1, for $H=1$, $H=2$ and $H>2$, $D$ takes
$(-10,6,9)$ and $U$ takes $(-2,-2,9)$. Both average 6.25.
Variance falls from 38.6875 to 22.6875. For an independent reshuffle,
check at one if the estimate is nonpositive and at two otherwise.
Two is better in expectation, yet the probability of choosing one rises
from $1/8$ to $1/4$ and expected regret from 0.78125 to 1.5625.
This is a limitation of the plug-in sign rule, not of conditioning itself.

\head{3\quad Scoring a decision}
\noindent
For each configuration $k$, write $\delta_k$ for its expected total
$C_1-C_2$ on a fresh draw. Select $j_k=1$ for a nonpositive estimate
and $j_k=2$ otherwise. Relative to always checking at two,
\[
  \text{extra vs. two}=\sum_{k:j_k=1}\delta_k,\qquad
  \text{regret}=\text{extra vs. two}-\sum_k\min(0,\delta_k).
\]
The second quantity compares the selected rule with choosing the cheaper
option for each configuration. It vanishes at the oracle even when the
first quantity is negative. For example, with differences $(-5,5,0)$,
a common choice of one costs the same as a common choice of two, but
either incurs regret five. These are comparisons of policies, not an
unbiased estimate of the selected policy from its training log.

\newpage
\head{4\quad Use past bills to choose the next check}
\noindent
Fix $1\le J\le K$. Each problem supplies an independent copy of an
exchangeable stream of $K$ grade--cost pairs. Assume $0<\ell\le L_i\le B$
with known cap $B$. Correctness and cost may be dependent.
Write $\theta=\Pr(H\le K)$ and let $\Pi$ contain all partitions into at most
$J$ nonempty batches. For $\pi\in\Pi$, its expected bill in units of $KB$ is
\[
 c_\pi=\sum_{(t,e]\in\pi}\frac{e-t}{K}g_t,\qquad
 g_t=\E[V_t/B],\qquad c=\min_{\pi\in\Pi}c_\pi .
\]
After $t$, each position has the same expected charge gated by $\{H>t\}$.

\sub{Algorithm.}
Start with $\widehat g=0$. For budget $T\ge KB$ in original units, repeat:
\begin{enumerate}
\setlength{\itemsep}{2pt}
\item Start a fresh problem only if at least $KB$ remains. Otherwise stop.
Choose a partition minimizing the display above with $\widehat g$ in place
of $g$; break ties by lexicographic order of endpoints.
\item Pay for and observe each entire batch until a hit or exhaustion.
Debit only the actual charges. Record the pass bit.
\item For every $t$, update $\widehat g_t$ to the mean of $U_t/B$ over
all problems so far, using each problem's own logging partition.
\end{enumerate}
Return the mean of the recorded bits. There is no unfinished problem.

\sub{Theorem: cost and precision.}
For $M=T/(KB)\to\infty$, uniformly over these laws,
\[
 M\E(\widehat\theta-\theta)^2
 = c\,\theta(1-\theta)+O_{K,B/\ell}(M^{-1/2}).
\]
A fixed partition with the same reserve and mean has $c_\pi$ instead.
This is a pointwise comparison of sample means, not a lower bound for
all estimators. Given the past, each new $U_t/B$ has mean $g_t$.
Appendix~A exploits this despite dependent bills and a random denominator.

\sub{Minimax limit for unit calls.}
Set $L_i=B=\ell=1$. Keep all exchangeable laws on $K$ bits; they need not
extend to longer sequences. Let $R_T$ be minimax MSE for the same
$\theta$, observing only bits. Competitors may interleave or abandon
problems but must commit to and pay for whole batches within the same
caps (Appendix~B). For lengths $d_j$ of partition $\pi$, put
\[
 a_\pi=\tfrac12\!\left[1-\sum_j(d_j/K)^2\right],
 \quad a=\max_{\pi\in\Pi}a_\pi,\quad f(s)=s(1-s)(1-as).
\]
Then with $M=T/K$,
\[
 M R_T=f(\theta_*)+O_K(M^{-1/2}),\qquad
 \theta_*=\frac{1}{1+a+\sqrt{1-a+a^2}} .
\]
Both the learner and any fixed partition into $J$ batches with sizes
differing by at most one, in any order, attain this leading term. A least favorable law
has either no hit or one uniformly placed hit. At $K=8,J=2$,
$4+4$ gives $0.219854936686$, requiring about $12.06\%$ fewer unit calls
to first order than one batch for the same small worst-case MSE.
It need not minimize the bill for a particular law (§1).

\begin{center}
\begin{tabular}{lrrrr}
\toprule
First batch $j$ & 1 or 7 & 2 or 6 & 3 or 5 & 4\\
\midrule
Worst coefficient & 0.23653 & 0.22717 & 0.22167 & 0.21985\\
\bottomrule
\end{tabular}
\end{center}
\capline{\textbf{Table 1.} Calculated from $f(\theta_*)$ with $a=j(8-j)/64$
for each fixed two-batch mean. No benchmark observations enter the table.}
\newpage
\appendix
\head{A\quad From predictable checks to precision}
\noindent
Couple the algorithm to an infinite iid sequence of potential problems,
continuing the same updates even past the budget. Let $\mathcal F_i$ be
the history through problem $i$, $W_i$ its actual bill divided by $KB$,
$Y_i$ its pass bit and $v=\theta(1-\theta)$. Then
$\gamma=\ell/(KB)\le W_i\le1$. The selected partition $\pi_i$ is
$\mathcal F_{i-1}$-measurable. The next potential problem is independent of this
history; hence $Y_i$ has conditional mean $\theta$ and variance $v$
regardless of $\pi_i$. Appendix~C gives
$\E[U_{i,t}/B\mid\mathcal F_{i-1}]=g_t$ for every $t$, even as the
logging partition changes.

\sub{Predictable excess.}
At deterministic $n$, $0\le U_{i,t}/B\le1$ and centered updates
are martingale differences, orthogonal across problems. Hence
\[
 \E e_n^2\le\sum_{t=0}^{K-1}\E(\widehat g_{n,t}-g_t)^2\le K/n,
 \qquad e_n=\max_{t<K}|\widehat g_{n,t}-g_t|.
\]
Because partition weights sum to one, comparing the empirical and true minimizers gives
$0\le d_i=\E[W_i\mid\mathcal F_{i-1}]-c=c_{\pi_i}-c\le2e_{i-1}$ for $i>1$,
and $d_1\le1$.

\sub{Stopping.}
For $M\ge2$, put $Q_n=\sum_{i\le n}W_i$.
The bounded stopping time is
\[
 N=\min\{n:Q_n>M-1\},\quad M-1<Q_N\le M,\quad
 M-1<N\le m=\lceil M/\gamma\rceil .
\]
The strict inequality permits another start at exact equality.
By nonnegativity and the triangle inequality,
$\|\sum_{i\le N}d_i\|_2\le1+2\sum_{n=1}^{m-1}\sqrt{K/n}
=O(\sqrt{Km})$. We sum deterministic-time bounds, not a bound at
random $n=N$. The remaining term $Q_N-cN-\sum_{i\le N}d_i$ is a stopped
martingale with second moment at most $m$. Thus
$\|M-cN\|_2=O_{K,B/\ell}(\sqrt M)$.

\sub{Random denominator.}
For $S_n=\sum_{i\le n}(Y_i-\theta)$, stopping $S_n^2-nv$ gives
$\E S_N^2=v\E N$. Doob's fourth-moment inequality and expansion of
the fourth moment of independent bounded centered bits give
$\|S_N^2\|_2\le\|\max_{n\le m}|S_n|\|_4^2=O(m)$.
Since $M/N\le2$ and $c\le1$,
\[
 \left|M/N^2-c^2/M\right|
 =\frac{|M-cN|}{M^2}\frac{M}{N}\left(\frac{M}{N}+c\right)
 \le6|M-cN|/M^2.
\]
Cauchy--Schwarz therefore yields
$M\E(S_N/N)^2=c^2v\E N/M+O_{K,B/\ell}(M^{-1/2})$.
Use $c\E N=M+O_{K,B/\ell}(\sqrt M)$ to conclude. A prescribed
partition has $d_i=0$ relative to its own cost. No finite-sample
unbiasedness of the pass mean is assumed.

\sub{Unit-cost upper bound.}
On a passing problem mark one success uniformly among the successes.
Exchangeability makes its position uniform on $1,\ldots,K$. Failure
through $t$ on such a problem requires that mark to come later.
Thus $g_t=\Pr(H>t)\le1-\theta t/K$, simultaneously tight when a pass
has exactly one success. Hence $c_\pi\le1-\theta\sum_{i<j}d_i d_j/K^2=1-a_\pi\theta$.
Given exactly one hit, this is the unit-cost search with $m=K$
and location probabilities $1/K$ of Agnetis et al.~\cite[Eq.~(2), p.~5; Lemma~4, p.~7]{ag}.
The issue here is its mixture with no hit and the information limit in
Appendix~B. Splitting a batch strictly decreases the sum of squared lengths. Moving one
call from a longer batch to a shorter one does likewise whenever they differ
by at least two. Hence exactly the balanced $J$-batch partitions maximize
$a_\pi$. Their worst product of variance and cost is also the learner's:
the same single-success mixture attains equality for every partition.
Maximizing $f$ gives §4 by $f'(s)=1-2(1+a)s+3as^2$; $a=0$ gives
$\theta_*=1/2$. Table~1 uses $a_\pi=j(8-j)/64$ for each split.

\newpage
\head{B\quad A matching information bound for unit calls}
\noindent
$R_T$ takes the infimum over policies and estimators of the supremum
of MSE over all exchangeable laws $F$ on $K$ bits. There are no features
or side information. Policies may interleave, revisit or abandon problems,
using at most $J$ batches and $K$ calls per problem. Each batch size is
committed before any of its outcomes are seen; every call is paid and the
pathwise cap is $T$. Decisions and estimates use only the transcript and
independent private randomness, with rules and seed law independent of $F$.

\sub{One problem.}
Let a problem have no successes with probability $1-\theta$, and one
uniformly placed success otherwise. After a hit all remaining bits are
zero. Further batches cannot add information, so consider a deterministic
local plan stopped at the first hitting batch. Its all-failure checkpoints
are $0=b_0<\cdots<b_m=b\le K$, $m\le J$. For $b>0$ the hit probability
is $\theta b/K$ and the position given a hit is parameter-free. Thus
\[
 I_b(\theta)=\frac{b/K}{\theta(1-\theta b/K)},\qquad
 D_\theta=\sum_{i=1}^m (b_i-b_{i-1})(1-\theta b_{i-1}/K)
\]
are the information and expected calls. Extending the last batch to $K$
cannot increase $D_\theta/b$, since its weight is the smallest. The
extended partition costs at least $K(1-a\theta)$ in expectation by
Appendix~A. Thus $D_\theta/b\ge1-a\theta$ and
$I_b(\theta)\le\lambda D_\theta$ with $\lambda=1/[K f(\theta)]$
for $0<\theta<1$. Zero calls give zero information. Condition on private randomization
to cover mixed plans.

\sub{Interleaving.}
An earlier adaptive multi-coin decomposition appears in Lee and Valiant~\cite[Lemma~18]{lv}.
For a related reduction to one problem see Lin et al.~\cite[§C.2.1, p.~18;
Lemma G.3, pp.~31--32]{lin}; here the objective is hard-budget MSE rather
than decision regret. At a local history $h$ let $i(h,a)$ be conditional
Fisher information in a permitted next batch of length $a$. Define backwards
\[
 P(h)=\max\{0,\max_a[i(h,a)-\lambda a+\E_\theta(P(h')\mid h,a)]\},
\]
with zero at terminal histories. Conditional likelihood scores have mean zero;
their cross products vanish in expectation. Thus the recursion maximizes
expected information less priced cost and $P(\varnothing)=0$ by the
one-problem bound. This pointwise maximum is used only as a bound.

Condition on the policy seed. At a fixed transcript, action choices are
determined by its past, and likelihood factors over problem prefixes.
The conditional law of the next batch is therefore its local law.
Summing $P$ over open problems, a new problem adds zero, retirement
only decreases the sum, and each batch increases it in conditional expectation
by at most $\lambda a-i(h,a)$. The sum starts at zero and ends nonnegative.
Telescoping over at most $T$ batches and using score orthogonality again
bounds total information by $\lambda T$, also with the seed included.

\sub{From information to MSE.}
Total information is at most $M/f(\theta)$. On
$|\theta-\theta_*|\le h=M^{-1/4}$ for sufficiently large $M$, take
prior density $\cos^2(\pi(\theta-\theta_*)/(2h))/h$. It vanishes at
the endpoints and has information $\pi^2/h^2$. Clip estimates to $[0,1]$
without increasing risk. Integration by parts against the joint density
gives expected product of error $\widehat\theta-\theta$ and joint score
equal to one. Given the policy seed there are finitely many histories
and the support is constant on this interval. Data and prior scores are
orthogonal by conditional centering. Since $(1/f)'(\theta_*)=0$ with
bounded second derivative nearby, Cauchy--Schwarz gives
\[
 M R_T\ \ge\
 \left[1/f(\theta_*)+O_K(h^2)+\pi^2/(M h^2)\right]^{-1}
 =f(\theta_*)-O_K(M^{-1/2}).
\]
\newpage
\small\head{C\quad What the whole stopped batch identifies}
\noindent
For precedents in stopped sampling see Janardan~\cite[Theorem~2.1]{jan}
on sequential checks and Salehi and Seber~\cite[(4)--(5)]{salehi} on conditioning
a first draw. For simple closed continuation regions, uniqueness of bounded unbiased
estimators of multinomial probabilities based on endpoint counts is classical;
see Bibbona and Rubba~\cite[Thm.~2.2,
pp.~4--5; grouped sampling in §4, pp.~9--10]{br}. Our focus is the explicit
cross-schedule cost formula for the observed whole-batch log.

\sub{An observable starting point.}
For $0\le t<K$ let $V_t=L_{t+1}\ind\{H>t\}$.
If position $t+1$ was never purchased then a hit has already occurred,
so $V_t$ is known to be zero. For a target batch $(t,e]$, the event of
reaching it is $\{H>t\}$. Permuting positions after $t$ gives equal
expected gated costs there. Thus $(e-t)V_t$ estimates the expected
batch charge without bias, even if the target would buy unseen positions.

\sub{Condition on the observed multisets.}
Let $S$ consist of the unordered failure costs and unordered success
costs, with multiplicities. Their sizes determine $n$ and $r$ and hence
$b$ by the known logging partition. Conditional on $S$, the $r$ successes
occupy a uniform subset of the final batch; earlier batches failed.
Each class's marks are independently uniformly assigned to its positions.
Indeed all compatible arrangements are related by permutations of the
observed prefix preserving the stopping event between those arrangements;
the unseen suffix imposes no further restriction. Repeated costs can be
temporarily labeled to count permutations. This conditional law is common
to all exchangeable models.

Consequently $p_t=\Pr(H>t\mid S)$: for $t$ in the last batch all $r$
successes must fit after $t$. The events of failure through $t+1$ and
first success at $t+1$ give $\E[V_t\mid S]=U_t$.
For the logging schedule with $r>0$, batches before the last contribute
$(n-b)A$ and the last contributes $(b-r)A+rR$. With no hit the sum
is $KA$. Both are the actual bill.

\sub{Completeness.}
Suppose an integrable $g(S)$ has mean zero under every law in the model.
Restrict to iid pairs with failure probability $u\in(0,1)$ and arbitrary
finite-support cost distributions $P_0,P_1$ conditional on grade.
Let $f=n-r$. If $f<K$, $n$ is the first logging endpoint strictly greater
than $f$: $n-b\le f<n$. Thus $r=n-f$ and $b$ are determined by $f$.
The probability of this state is $\binom br u^f(1-u)^r$; the remaining
state $f=K$ has probability $u^K$. Their distinct lowest powers of $u$
imply linear independence by successively comparing coefficients.
For each $f$ the conditional mean of $g$ must therefore vanish for
every $P_0,P_1$.

Fix finite supports containing any proposed multisets. This conditional
mean is a polynomial in the two vectors of masses, homogeneous of degrees
$f,r$ separately. Scaling off the probability simplices shows it vanishes
on the positive orthants. Each monomial coefficient is the corresponding
value of $g$ times positive multinomial counts, so $g$ vanishes pointwise,
including empty classes. This proves completeness of $S$, not sufficiency
of the two means alone.

\sub{Optimality and scope.}
Fix the logging partition. Condition any estimator unbiased under all
exchangeable laws for this design on $S$ using the common conditional law. Its difference from the proposed sum has zero mean for
all laws and hence vanishes by completeness. Conditional variance
decomposition gives the stated minimum and uniqueness up to null sets,
also for any fixed linear contrast. This does not certify an estimate minimized and
reported on the same log, or exchangeability of stored seed order.

Unbiasedness averaged over designs would not suffice. Let an independent
fair coin choose logging at $1+1$ or $2$, targeting $1+1$. Write $V$ for
our design-specific bill estimate. Returning $3/2$ under the former and
$2V-3/2$ under the latter is unbiased after mixing. With unit costs and
exactly one uniformly placed hit its variance is zero versus $1/8$ for $V$.
The learner needs only conditional unbiasedness given the past.

\sub{Permutation moments.}
Condition on the first two grades, drawn without replacement given the
group success count. Each estimate is linear in the eight costs, with
zero weights on unobserved positions. Within each grade class of size $m$,
let $w_i$ be these weights and $x_i$ the fixed lengths. Uniform assignment
has mean $\bar w\sum x_i$ and variance
$\sum(w_i-\bar w)^2\sum(x_i-\bar x)^2/(m-1)$ by the covariance of two
draws without replacement (zero variance for $m\le1$; omit empty classes).
Add the independent class contributions, average first and second moments
over the grade pair, and subtract each group's squared mean before summing
variances. This needs only class sums, sums of squares, and products of
class sums aggregated by success count.
Equivalently, average over all $8\cdot7$ ordered first pairs in a group:
the remaining order cannot affect $D_0,D,U$.
\newpage
\head{D\quad A narrower model and a different finite rule}
\noindent
Keep Appendix~B's unit costs, no side information and whole-batch
interleaving constraints. Only here let each problem draw $p\sim F$ with conditionally iid
Bernoulli$(p)$ calls. Then $\theta=\E[1-(1-p)^K]$. Jensen gives
$g_t=\E(1-p)^t\le(1-\theta)^{t/K}$, tight at constant $p$.
Write $c_*(s)=\min_{\pi\in\Pi}\sum_{(t,e]\in\pi}(e-t)(1-s)^{t/K}/K$.
Section 4 bounds the leading minimax coefficient above by
$\max_s s(1-s)c_*(s)$.

For the reverse bound fix a maximizing $s\in(0,1)$ and let $q=(1-s)^{1/K}$ be the active type’s single-call failure rate.
Mix $p=1-q$ with probability $\theta/s$ and $p=0$ otherwise,
$s-\delta<\theta<s$. After a hit the type is known.
In Appendix~B's notation a local plan hits with probability
$\theta\alpha$, $\alpha=(1-q^b)/s$; conditional details add no information.
Its information is
$\alpha/[\theta(1-\theta\alpha)]\le(s/\theta)(q^{-b}-1)/s^2
\le(s/\theta)b/[Ks(1-s)]$ by convexity. Survival to $t$ is at least
$q^t$, so extending the last batch as before gives $D_\theta/b\ge c_*(s)$.
The same interleaving argument bounds information by
$(s/\theta)M/[s(1-s)c_*(s)]$. Use the one-sided prior
$(2/\delta)\sin^2(\pi(\theta-s+\delta)/\delta)$ with $\delta=M^{-1/3}$:
prior information $4\pi^2/\delta^2=o(M)$, and $s/\theta\to1$ uniformly.
The score argument gives the matching limit.

For $K=8,J=2$, the $4+4$ curve peaks at $s=1-y^2$ with
$y=(1+\sqrt{41})/10$. There $j+(8-j)q^j$ is convex with increments
from three and four of opposite signs:
$(1-q)(1+q+q^2-4q^3)<0$ and $(1-q)(1+q+q^2+q^3-3q^4)>0$
since $2^{-1/8}\le q<1$. Thus the coefficient is
$(1-y^2)y^2(1+y)/2\simeq0.215529$, not the finite-exchangeability
coefficient in Table~1.

\sub{Different end rule.}
Unlike §4, here a fixed split $j+(8-j)$ starts whenever the first $j$
unit calls fit. If they all fail and the suffix cannot be paid, discard
the unfinished problem but not its charge. See also Zhang, Wen and
Chen~\cite[§D.3, p.~24]{zhang} on unfinished tasks. At $T=1{,}024$
the worst MSE of the completed mean for $4+4$, scaled by $M=T/8$,
lies between $0.2158415$ and $0.215842$. Each other split exceeds
$0.2169502$ already at $p=0.075$. This does not rank all estimators
or certify §4's reserve policy at finite budgets.

\medskip
\noindent
Write $q_j=\E(1-p)^j$ and $u=\E(1-p)^8/q_j$ for $q_j>0$ ($q_j=0$ gives zero risk).
For $n$ completed problems, $h$ needing both batches, put
$r=T-jn-(8-j)h$. The terminal mass is $\binom nh q_j^h(1-q_j)^{n-h}$
times $1$ for $0\le r<j$, $q_j$ for $j\le r<8$ (a failed first batch
cannot be followed up), and zero otherwise.
Conditional failures are binomial $(h,u)$ since completion depends only on
first-batch outcomes. Conditional MSE is
$[hu(1-u)+(h-nq_j)^2u^2]/n^2$ against failure rate $q_j u$.

For $j=4$, Jensen gives $q_j\le u\le1$. Set $u=q_j+(1-q_j)z$.
Writing $A=h/n^2$, $B=(h-nq_j)^2/n^2$, the Bernstein controls in $z$
are $A q_j(1-q_j)+B q_j^2$, $A(1-q_j)/2+B q_j$, $B$.
Weight by terminal mass and $M=128$; sum and elevate $q_j$ to degree
260. The script \texttt{finite.py} rounds upward on a $10^{-14}$ grid
and alternately bisects $z,q_j$ by upward midpoint averaging. On all
15 terminal rectangles every control lies below $0.215842$; basis weights
are nonnegative and sum to one. Lower witnesses use constant difficulty:
$q_j=u=0.74004$ for four and $p=3/40$ for the rivals.

\newpage
\head{Data and code availability}
\noindent
This edition contains no benchmark observations or empirical results.
The numerical examples and Table~1 can be checked from the formulas above.
The Python scripts named below are not included in this preprint.
The examples illustrate the assumptions; they do not test
how a model behaves on real questions.

\sub{Guide to the calculations.}
The conditional estimates in §2 use only the observed prefix
(\texttt{batch.py}). For the eight-position example, compare all positions
of the single success (\texttt{test\_moments.py}). Section~3 is checked
against the two actual charges for each synthetic configuration
(\texttt{test\_narrative.py}). For §4, \texttt{policy.py} implements the
reserve rule and \texttt{exchangeable.py} computes Table~1.
Appendix~D's finite comparison instead starts a problem when only the
first batch fits (\texttt{finite.py}). The two stopping rules must not
be interchanged.

\sub{AI use.}
Codex and multiple AI agents contributed to idea development, proofs,
literature searches, recomputation, writing and cross-checks.
These checks do not constitute independent human expert review.

\sub{Broader impact.}
A cost recommendation based on an unreliable grader or a changed
generation process can waste compute and misstate the quality of a model.

\begingroup\small
\renewcommand{\refname}
\endgroup

\end{document}